\pdfoutput=1
\documentclass[letterpaper]{article} 
\usepackage[preprint]{aaai2027} 
\usepackage[hyphens]{url} 
\usepackage{graphicx} 
\usepackage{natbib} 
\usepackage{caption} 
\usepackage{amsmath,amssymb,amsthm,booktabs,array,graphicx}
\usepackage[ruled,vlined,linesnumbered]{algorithm2e}
\DontPrintSemicolon
\SetKwInput{KwInput}{Input}
\SetKwInput{KwOutput}{Output}
\SetKw{Continue}{continue}
\SetKwProg{Proc}{Procedure}{}{}
\newcommand{\se}{\mathrm{SE}(3)}

\newcommand{\G}{\mathcal{G}}
\newcommand{\U}{\mathcal{U}}
\newcommand{\A}{\mathcal{A}}
\newcommand{\Q}{\mathcal{Q}}
\newcommand{\B}{\mathcal{B}}
\newcommand{\Ext}{\mathcal{E}}
\newcommand{\pdpsingle}{\textsc{PDP}_{\mathrm{single}}}
\newtheorem{definition}{Definition}

\newtheorem{theorem}{Theorem}
\newtheorem{lemma}{Lemma}

\title{Parallel Disassembly Planning via Lazy Multi-Heuristic Search}
\author{Yorai Shaoul}
\affiliations{}
\newcommand{\openingillustration}{%
\par\noindent
\begin{minipage}{\textwidth}
\centering
\includegraphics[width=\textwidth]{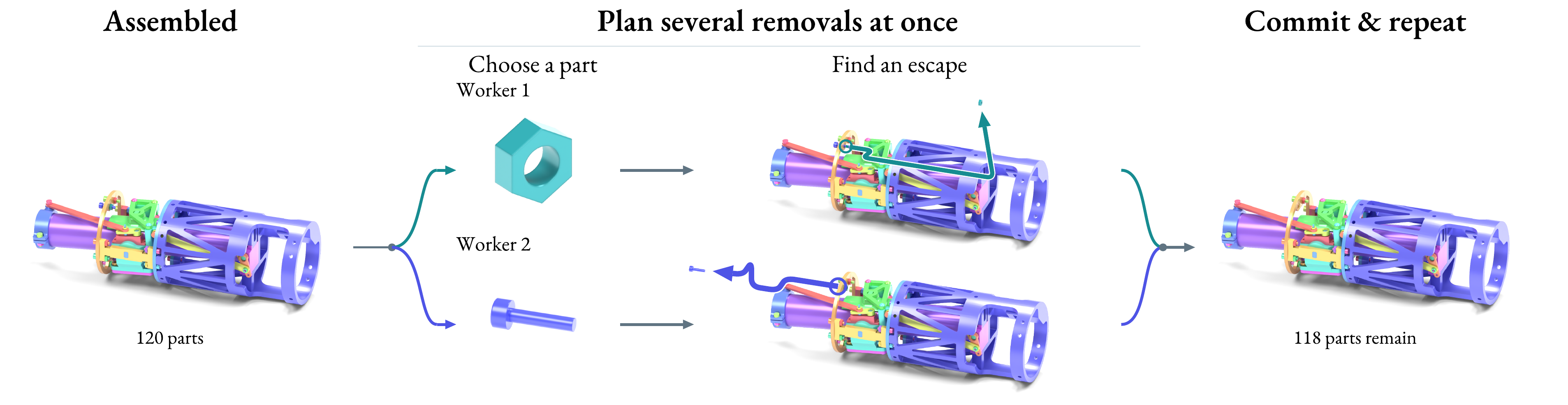} 
\captionof{figure}{Parallel Disassembly Planning (PDP) is a parallel search algorithm for 
assembly planning. PDP plans disassembly paths for multiple parts concurrently, quickly finding assembly precedence orderings and geometric motion plans for problems with large numbers of parts. PDP is theoretically complete and finds collision-free plans.} 
\label{fig:teaser} 
\end{minipage}\par
\vskip\dbltextfloatsep 
}
\makeatletter
\let\aaaititleblock\@maketitle
\def\@maketitle{\aaaititleblock\openingillustration}
\makeatother
\begin{document}
\maketitle

\begin{figure*}[!t]
\centering
\includegraphics[width=\textwidth]{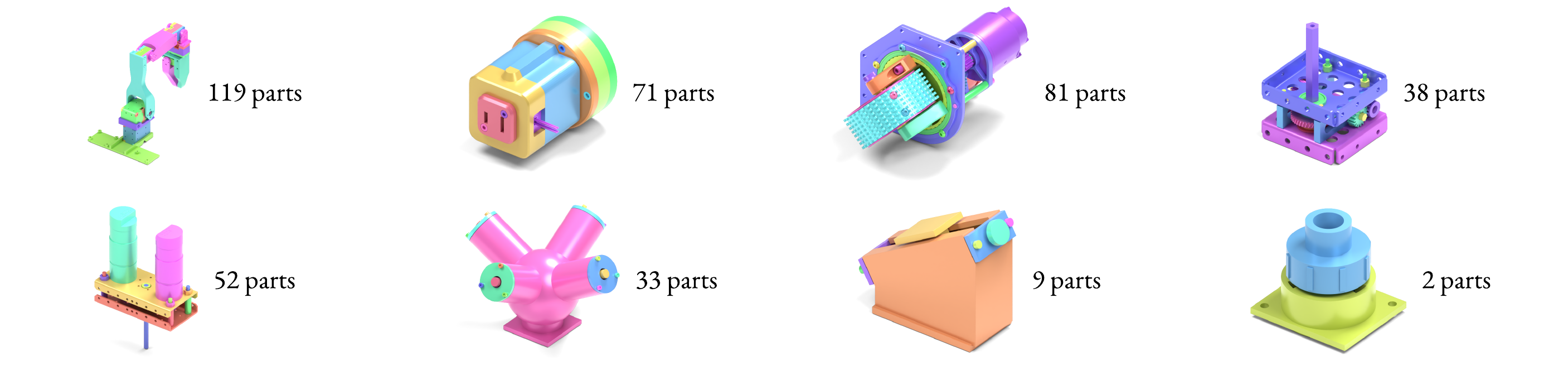}
\caption{Eight representative assemblies from our 69-assembly benchmark, which spans complex electromechanical systems from robotics and aerospace alongside smaller couplers and interfaces (2,282 collision-free rigid parts in total; 2--201 parts per assembly, mean $33.1$, $\mathrm{SD}=34.7$, median $25$, with 52 assemblies of $\ge 10$ parts and 14 of $\ge 50$).}
\vspace{-0.2cm}
\label{fig:primary-assemblies}
\end{figure*}

\begin{abstract}
Computing collision-free assembly orders and motions from a 3D CAD model is a foundational problem across autonomous robotic assembly, design verification, and manufacturing process planning.
Despite its importance, existing approaches to this joint combinatorial and geometric planning problem remain largely impractical due to prohibitive runtimes or a lack of completeness and collision-free guarantees.
Consequently, downstream robotic and manufacturing workflows still rely on manually specified precedence graphs, solving only a subset---or sometimes none---of the full problem computationally.
To bridge this gap, we present Parallel Disassembly Planning (PDP), an algorithm that efficiently computes collision-free assembly sequences and motions from CAD via assembly by disassembly.
PDP efficiently explores the vast search space spanning discrete part orderings and 6-DoF motions through tight clearances, by dynamically focusing exploration at both levels.
At the combinatorial high level, PDP focuses compute on promising parts by dispatching prioritized batches of candidate extractions in parallel, exploiting obstacle monotonicity to commit all valid removals per batch.
At the geometric low level, PDP focuses single-part planning via lazy multi-heuristic graph search, adaptively steering expansions toward productive exterior goals and validating collisions only along promising paths.
PDP is provably resolution complete, and on a new 69-assembly benchmark of robotics and aerospace mechanisms up to 201 parts, it solves $74.9\%$ of trials within 5 seconds---versus $14.0\%$ for the strongest baseline at that time. Visit \url{https://parallel-disassembly-planning.github.io} for demonstrations.
\end{abstract}

\section{Introduction} 
\label{sec:introduction}
Effective and fast algorithms for assembly planning, which produce a part precedence ordering and motions from a 3D CAD model, could be key enablers across robotics and manufacturing.
The goals in both domains are conceptually simple: in robotics, we want autonomous systems to assemble products from individual components; in manufacturing, we want a process flow by which technicians or automated lines combine parts into a final product.
As such, both domains share a difficult coupled combinatorial and geometric planning problem: determining a discrete installation sequence among potentially hundreds of components while ensuring each part admits a continuous, collision-free 6-DoF path through the narrow clearances left by previously installed parts~\cite{tian2022assemble}.

Despite the clear value of automating this step, assembly planning algorithms are rarely used in practice. 
In robotics, most autonomous assembly systems solve a simplified problem that assumes a valid precedence ordering or dependency graph is given prior to planning robot motions~\cite{dogar2019multirobot,huang2025apex,hartmann2026wrap}---information that is rarely available.
In manufacturing, practitioners seldom use automated tools for this task and instead mentally reason about geometric blocking relationships across many parts by hand~\cite{enomoto2020process}.
 
Motivated by this gap, recent work has sought to automate assembly planning algorithmically~\cite{tian2022assemble,lei2025state,bayraktar2026peel}.
Yet existing planners still struggle on two fronts: scaling efficiently to large, tightly fitted assemblies, and guaranteeing completeness and strictly collision-free solutions.
To overcome both challenges, we introduce Parallel Disassembly Planning (PDP), an efficient, certifiably collision-free, and resolution-complete geometric assembly planner (Fig.~\ref{fig:teaser}).
Our contributions are threefold: (1) \textbf{PDP}: an efficient assembly-planning algorithm combining shared multi-goal graph search, lazy collision checking, and concurrent multi-removal batching; (2) \textbf{a theoretical analysis} establishing the resolution completeness of PDP; and (3) \textbf{an extensive evaluation} on a new benchmark against existing planners, together with component ablations and a resource-scaling study.

\section{Background and Related Work}
\label{sec:related}

To ground our discussion, we first formulate the assembly planning problem and survey the state of the art.

\subsection{Assembly Planning Problem Formulation}
\label{sec:problem}
We seek an order in which to install the rigid parts of an assembly, together with a collision-free motion that brings each part to its assembled pose.
Let $\A=\{(P_1,x^1_{\mathrm{asm}}),\ldots,(P_N,x^N_{\mathrm{asm}})\}$ be an assembly of $N$ rigid parts, where each tuple pairs a part $P_i$ with its assembled pose $x^i_{\mathrm{asm}}\in\se$ in a shared world frame.
With a slight abuse of notation, we write $P_i\in\A$ for a part of the assembly.
Let $\hat{A}\subseteq\A$ be a partial assembly, whose parts are at their assembled poses.
We define the free configuration space $\Q^i_{\mathrm{free}}(\hat{A})$ of a part $P_i\notin\hat{A}$ as the set of poses where it does not collide with the partial assembly. Namely, $\Q^i_{\mathrm{free}}(\hat{A}) := \{x\in\se:\B^i(x)\cap\B(\hat{A})=\emptyset\}$, 
where $\B(\hat{A})$ is the volume occupied by the partial assembly and $\B^i(x)$ is the volume occupied by part $P_i$ at pose $x\in\se$.
An insertion path for a part $P_i$ brings it to its assembled pose without colliding with the parts already assembled; that is, the path stays within $\Q^i_{\mathrm{free}}(\hat{A})$.
One way to denote such a path is as a piecewise-linear sequence of waypoints $\pi^i = \{x^i_t\}_{t=1}^{T}$ ending at $x^i_T=x^i_{\mathrm{asm}}$, where the horizon $T$ is not fixed a priori.
The path may start from any pose outside the partial assembly, $x^i_1\in\Ext^i(\hat{A})$, where $\Ext^i(\hat{A})$ is the set of poses at which the part lies outside the bounding box of $\B(\hat{A})$.
An assembly plan produces insertion paths $\pi^i$ and an assembly order $\prec$ so that each part $P_i\in\A$ is moved to its assembled pose without colliding with the parts $\hat{A}$ already assembled: $\hat{A}=\{P_j\in\A:P_j\prec P_i\}$. Our objective is a feasible plan within a computation budget. We now turn to discuss existing work solving this problem.

\subsection{Assembly Planning through Disassembly}
Arguably, the most popular approach to assembly planning is assembly by disassembly~\cite{ghandi2015review,tian2022assemble}. Its appeal is twofold. First, this paradigm is conceptually simple: starting with an assembly $\hat{A} = \mathcal{A}$, parts $P_i \in \hat{A}$ are considered sequentially and attempted to be removed. Each successful removal reduces the partial assembly to $\hat{A} = \hat{A} \setminus \{P_i\}$ and the problem is reduced to a smaller instance. When all parts are removed, the solution is reversed and returned. Second, this paradigm is computationally tractable. Instead of reasoning about the entire assembly at once, assembly-by-disassembly effectively reduces the assembly planning problem to a series of single-part motion planning problems, which is a familiar problem in robotics.

A key bottleneck in this outer loop is determining the order in which to attempt part extractions. A part $P_i$ may be completely blocked until another part $P_j$ is removed. As such, randomly choosing parts for extraction is suboptimal, and it is much better to try extracting $P_j$ before attempting $P_i$.
Outer-loop methods attempt to order extraction attempts in a more informative manner, using blocking or contact graphs, learned removability estimates, or online allocation to prioritize promising parts~\cite{watson2019blocking,cebulla2023speeding,harlacher2026glare,taniguchi2026simultaneous,tian2024asap}; yet common practice is still to select parts at random, and static or learned priors may not generalize across 3D mechanisms.

A complementary outer-loop direction is parallel planning, which distributes expensive edge evaluations or candidate part queries across workers~\cite{mukherjee2022epase,aguinaga2008parallel}.
In particular, concurrent work PEEL (included in our evaluation for a transparent comparison) runs multiple single-part queries in parallel in the outer disassembly loop and retains only the first solution in each batch~\cite{bayraktar2026peel}. While promising, parallelism alone still wastes computation when individual queries sample unproductively in narrow passages or when other completed removals in the same batch are discarded. In PDP, we show it is possible to retain many successful solutions within a batch while preserving completeness.

\subsection{Single-Part Motion Planning}
Within each outer-loop step, assembly planners frequently adopt sampling-based motion planners for single-part queries~\cite{lavalle1998rapidly,lavalle2006planning}, as in Assemble Them All (ATA)~\cite{tian2022assemble}, whose main baselines build on Rapidly-exploring Random Trees (RRT)~\cite{lavalle1998rapidly}, and in concurrent work PEEL~\cite{bayraktar2026peel}.

From a high level, RRT grows a tree rooted at $x^i_{\mathrm{asm}}$ toward configurations sampled in $\se$, checking candidate motions against $\B(\hat{A}\setminus\{P_i\})$.
Such exploration is effective when valid motions occupy a substantial region of configuration space, but in tightly fitted assemblies, useful configurations and connecting motions may occupy narrow passages in $\Q^i_{\mathrm{free}}(\hat{A}\setminus\{P_i\})$ that are unlikely to be sampled. As such, na\"ive application of sampling-based planners to the single-part motion planning problem tends to suffer from long computation times~\cite{aguinaga2008parallel,le2009path,ebinger2018general,dorn2021expansive,tian2022assemble,bayraktar2026scale}. Reflecting this cost, recent multi-part evaluations allow very long runtime limits for algorithms. For example, ATA allows 120 seconds per part query and 7,200 seconds per assembly, and PEEL allows 180 seconds per part query and 3,600 seconds per assembly. Yet, standard RRT baselines still time out frequently.

To make single-part motion proposals more productive, geometrically guided samplers bias RRT via adaptive sampling scales and local PCA directions, as in PEEL's MAB-RRT~\cite{bayraktar2026scale,bayraktar2026peel}, or along workspace Voronoi paths and configuration-space tunnels~\cite{dorn2021expansive,dorn2022framework,zhang2020cspace}. While this guidance accelerates exploration, these  planners still inherit the limitations of stochastic sampling---needing dense collision probing in narrow passages and offering only probabilistic  completeness. 
 
Alternatively to sampling-based motion planning for single-part queries, search-based planning explores poses $x\in\se$ implicitly over a graph of discrete actions~\cite{lavalle2006planning}. Like sampling-based planners, this paradigm avoids enumerating $\Q^i_{\mathrm{free}}$ in advance and scales to vast search spaces; unlike random sampling, however, it explores the space systematically and is well suited to tight clearances. The fundamental operation in search-based planning is \emph{expansion}: generating the neighboring successor states of a given graph vertex. For example, ATA's single-part planner runs progressive-depth breadth-first search (BFS) over object poses, generating successors by applying canonical forces and torques and rolling them out in a physics simulator so contact guides parts through constrained interfaces~\cite{tian2022assemble,zickler2009efficient}. While this promotes single-action productivity, simulator-induced transitions require tuning contact stiffness, damping, resolution, and solver parameters~\cite{drakehydroelastic,mujocomodeling} which are hard to automatically tune for general CAD models, incur a costly rollout per candidate action, and rely on penalty-based penetration tolerances that can produce colliding motions rather than strictly collision-free geometric paths~\cite{tian2022assemble}.

Luckily, BFS is only one algorithm in the search-based planning family, and physics simulation is only one way to generate successors. More powerful heuristic search algorithms---such as A*, Weighted A*, and Multi-Heuristic A* (MHA*)~\cite{hart1968formal,pohl1970heuristic,cohen2011single,aine2016multi}---paired with lightweight geometric motion primitives~\cite{cohen2010search} can explore high-dimensional spaces efficiently without physics rollouts. Yet, to our knowledge, shared multi-heuristic search over geometric motion primitives has not previously been leveraged for assembly planning.

Building on these observations, PDP addresses both the single-part and outer-loop bottlenecks together: it uses exact, lazy multi-heuristic graph search over geometric primitives for fast single-part extractions, maintains an online priority queue for informed part selection, and runs a parallel outer loop that retains all completed removals per batch to produce a sequential plan (Fig.~\ref{fig:teaser}).

\begin{figure}[t]
\centering
\includegraphics[width=\columnwidth]{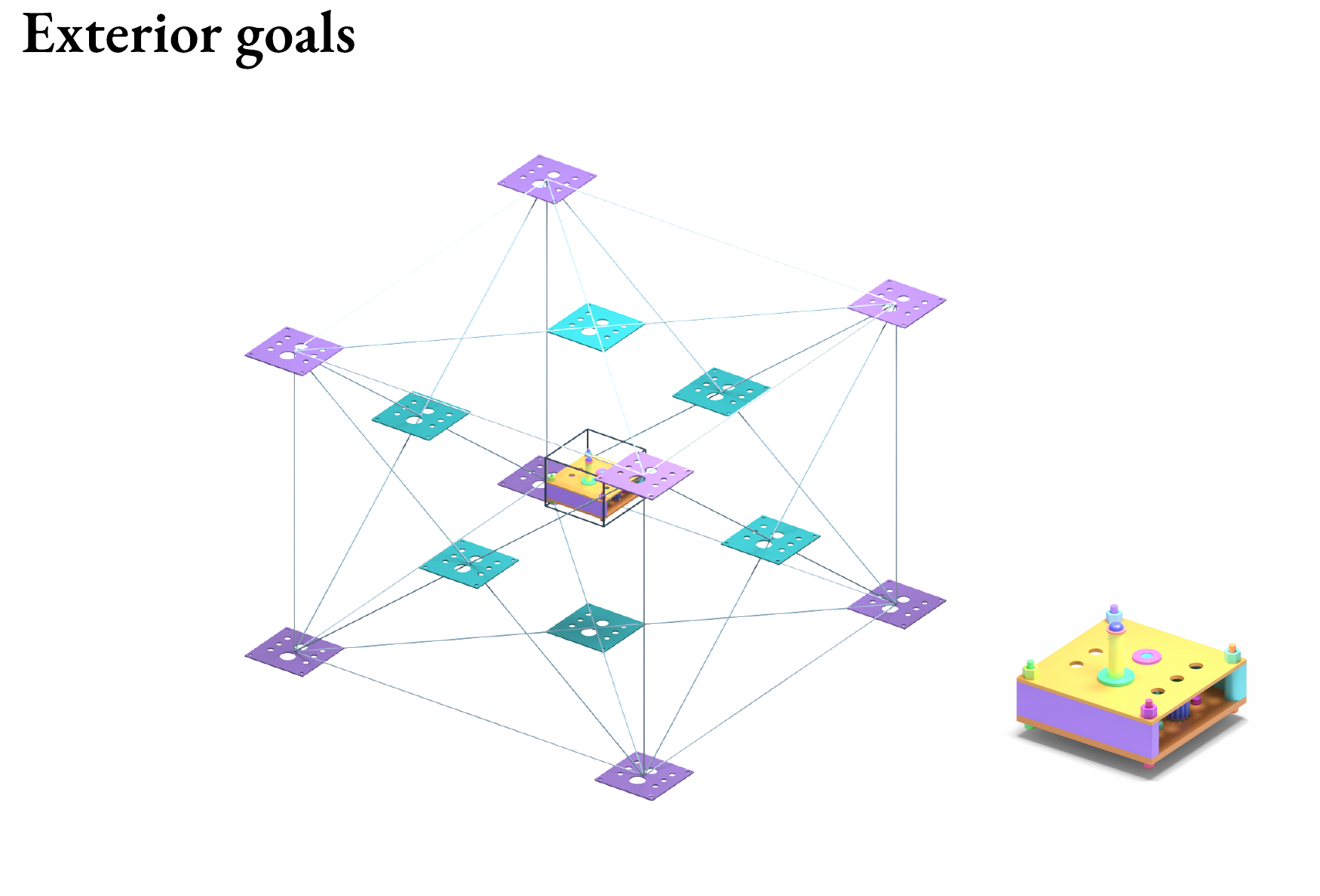}
\caption{Exterior goal poses of the gearbox cover around the assembly bounds (assembled gearbox on the right).}
\label{fig:goals}
\end{figure}
\section{Parallel Disassembly Planning (PDP)}
\label{sec:method}
PDP is a fast, certifiably collision-free, and resolution-complete planner for assembly by disassembly.
It achieves these properties through three core insights: (i) within each single-part query, no single exterior goal reliably guides an entire escape path, and multi-heuristic search can be leveraged to adaptively prioritize productive directions during the search process; (ii) kinematic motion planning is sufficient for assembly planning and can be quickly carried out using geometric motion primitives, circumventing the need to call expensive physics simulators as well as opening the door to using lazy search techniques; and (iii)~in the outer loop, extraction paths planned concurrently for multiple parts from the same partial assembly remain valid in any sequential order, allowing all completed removals in a batch to be committed without re-validation.

We develop $\pdpsingle$ in Sec.~\ref{sec:single}, introduce PDP's parallel outer loop in Sec.~\ref{sec:parallel}, establish resolution completeness in Sec.~\ref{sec:completeness}, and evaluate PDP in Sec.~\ref{sec:experiments}.

\subsection{PDP Single-Part Search ($\pdpsingle$)}
\label{sec:single}
\begin{algorithm}[!t]
  \small
  \SetKwProg{Proc}{Procedure}{}{}
  \caption{$\pdpsingle$: PDP single-part search}
  \label{alg:pdp-query}
  \KwInput{mover $P_i$, partial assembly $\hat{A}$,
           valid start $x^i_{\mathrm{asm}}$, budget}
  \KwOutput{removal path, or $\emptyset$}
  
  Construct $\G^i(\hat{A})$ and $\U_i$\label{line:construct_goals_prims}\;
  $g(x)\leftarrow\infty$ for all $x$;
  $g(x^i_{\mathrm{asm}})\leftarrow0$\label{line:init_g}\;
  $\mathrm{CLOSED}\leftarrow\emptyset$;
  $\mathrm{parent}(x^i_{\mathrm{asm}})\leftarrow\bot$\label{line:init_closed}\;
  $\mathrm{OPEN}_j\leftarrow\{x^i_{\mathrm{asm}}\}$,
  $\alpha_j=\beta_j=1$,
  $H_j=h_j(x^i_{\mathrm{asm}})$ for each $j$\label{line:init_queues}\;
  
  \While{some $\mathrm{OPEN}_j\neq\emptyset$ and budget remains\label{line:while_open}}{
    Sample $r_j\sim\mathrm{Beta}(\alpha_j,\beta_j)$
    for each nonempty queue\label{line:sample_beta}\;
    $j\leftarrow\arg\max_j r_j$\label{line:select_queue}\;
    $x\leftarrow\textsc{PopMin}(\mathrm{OPEN}_j,f_j)$,
    where $f_j(x)=g(x)+w\,h_j(x)$\label{line:pop_min}\;
    \lIf{$x\in\mathrm{CLOSED}$}{\Continue\label{line:skip_closed}}
  
    $\pi_{\mathrm{exit}}\leftarrow
      \textsc{TryGoalConnections}(x,\G^i(\hat{A}))$\label{line:try_goal}\;
    \lIf{$\pi_{\mathrm{exit}}\neq\emptyset$}{
      \Return $\textsc{ExtractPath}(x)\mathbin{\|}\pi_{\mathrm{exit}}$\label{line:return_sol}
    }
  
    $h_{\min}\leftarrow\infty$\label{line:hmin_init}\;
    \ForEach{$u\in\U_i$\label{line:for_prims}}{
      $x'\leftarrow u(x)$\label{line:apply_prim}\;
      \If{$x'\notin\mathrm{CLOSED}$ and $g(x)+c(u)<g(x')$\label{line:succ_filter}}{
        \If{$\textsc{Validate}(x,u)$\label{line:validate_edge}}{
          $g(x')\leftarrow g(x)+c(u)$;
          $\mathrm{parent}(x')\leftarrow(x,u)$\label{line:update_g}\;
          Insert or update $x'$ in every $\mathrm{OPEN}_k$
          with priority $f_k(x')$\label{line:push_succ}\;
          $h_{\min}\leftarrow\min(h_{\min},h_j(x'))$\label{line:hmin_update}\;
        }
      }
    }
    $\mathrm{CLOSED}\leftarrow\mathrm{CLOSED}\cup\{x\}$\label{line:mark_expanded}\;
  
    \leIf{$h_{\min}<H_j$\label{line:progress_test}}{
      $H_j\leftarrow h_{\min}$; $\textsc{Reward}(j,1)$
    }{
      $\textsc{Reward}(j,0)$
    }
  }
  \Return $\emptyset$\label{line:return_empty}\;
  
  \Proc{$\textsc{Reward}(j,\rho)$\label{line:reward_proc}}{
    $\alpha_j\leftarrow\alpha_j+\rho$;
    $\beta_j\leftarrow\beta_j+(1-\rho)$\label{line:reward_update}\;
    \lIf{$\alpha_j+\beta_j>C$}{
      $(\alpha_j,\beta_j)\leftarrow
      \frac{C}{\alpha_j+\beta_j}(\alpha_j,\beta_j)$\label{line:reward_scale}
    }
  } 
  \end{algorithm}

Given a partial assembly $\hat{A}$ and candidate part $P_i\in\hat{A}$, $\pdpsingle$ searches for a collision-free removal path $\pi^i_{\mathrm{rem}}$ in $\Q^i_{\mathrm{free}}(\hat{A}\setminus\{P_i\})$ from $x^i_{\mathrm{asm}}$ to $\Ext^i(\hat{A})$ over an implicit graph of geometric motion primitives. 
Vertices represent poses $x\in\se$, and directed edges are induced by a finite primitive set $\U_i$: applying $u\in\U_i$ transitions $x$ to $x'=u(x)$ at positive cost $c(u)$ whenever the swept motion stays in $\Q^i_{\mathrm{free}}(\hat{A}\setminus\{P_i\})$.

Given this implicit graph, a natural first attempt is to run standard A* or Weighted A* with a distance heuristic  toward an exterior goal.
In part extraction, however, there is no single fixed target: $P_i$ may exit to \emph{any} pose in $\Ext^i(\hat{A})$, and its viable escape direction is unknown a priori.
Choosing a single exterior target $x^i_{\mathrm{goal}}\in\Ext^i(\hat{A})$ makes heuristic guidance brittle---whenever the geometry forces $P_i$ to first move \emph{away} from $x^i_{\mathrm{goal}}$ to circumvent obstacles before moving towards it, the search is pulled into a deep heuristic local minimum that must be exhausted before progress resumes.

To avoid committing to one direction, one can place $M$ candidate exterior goals $\G^i(\hat{A})=\{x^i_{\mathrm{goal},j}\}_{j=1}^{M}\subset\Ext^i(\hat{A})$ around the assembly's bounding box (e.g., at its vertices and face centers; Fig.~\ref{fig:goals}) and run Weighted A* independently toward each target.
Running these searches in isolation, however, is both wasteful and structurally limited.
Separate searches repeatedly rediscover the same free poses and blocked regions, and more importantly, a single extraction often changes direction mid-path---for instance, sliding toward one face to clear an internal slot before pulling toward another face or corner to exit.
When no single goal is informative along the entire trajectory, independent searches can each stall on different segments of the escape path.

Sharing a single graph across all $M$ goal-directed heuristics resolves both issues: poses discovered while making progress toward one exterior target immediately become available to every other target, letting the search compose escape paths across directions.
$\pdpsingle$ therefore builds on MHA*~\cite{aine2016multi} to search toward all $M$ exterior goals jointly over a single shared graph, scoring poses for each goal $x^i_{\mathrm{goal},j}\in\G^i(\hat{A})$ by
\begin{equation}
f_j(x)=g(x)+w\,h_j(x),\qquad h_j(x)=\mathrm{dist}(x,x^i_{\mathrm{goal},j}),
\label{eq:priority}
\end{equation}
where $g(x)$ sums primitive costs from $x^i_{\mathrm{asm}}$ ($g(x^i_{\mathrm{asm}})=0$), $\mathrm{dist}(\cdot,\cdot)\geq 0$ measures pose-to-goal distance, and $w>0$ scales heuristic guidance.

\paragraph{Multi-heuristic part extraction search}
\label{sec:shared}
Alg.~\ref{alg:pdp-query} details $\pdpsingle$ (shown with eager edge checks for clarity; lazy validation is introduced below).
$\pdpsingle$ begins by constructing the goal set $\G^i(\hat{A})$ and motion-primitive set $\U_i$ (line~\ref{line:construct_goals_prims}), initializing a shared cost table $g(x)$, $\mathrm{CLOSED}$ set, and backpointers $\mathrm{parent}(\cdot)$ (lines~\ref{line:init_g}--\ref{line:init_closed}), and seeding $M$ priority queues $\{\mathrm{OPEN}_j\}_{j=1}^{M}$---one per goal---with $x^i_{\mathrm{asm}}$, ordered by $f_j(x)$ in Eq.~\eqref{eq:priority} (line~\ref{line:init_queues}).
While these queues mirror those of $M$ separate Weighted A* searches, here they are coupled through mututally informed state expansions.

$\pdpsingle$ proceeds iteratively.
In each iteration of the main loop (line~\ref{line:while_open}), it uses Dynamic Thompson Sampling (DTS)~\cite{phillips2015ensemble} to decide which goal queue is currently most productive to expand.
DTS maintains a distribution $\mathrm{Beta}(\alpha_j,\beta_j)$ per goal queue, initialized with $\alpha_j=\beta_j=1$ (line~\ref{line:init_queues}) and updated online to reward or penalize queues during the search.
Specifically, $\pdpsingle$ samples $r_j\sim\mathrm{Beta}(\alpha_j,\beta_j)$ for each nonempty queue, selects $j=\arg\max_j r_j$, and pops its minimum-$f_j$ pose $x$ from $\mathrm{OPEN}_j$ via $\textsc{PopMin}$ (lines~\ref{line:sample_beta}--\ref{line:pop_min}), skipping $x$ if already closed via another queue (line~\ref{line:skip_closed}).

When an unclosed pose $x$ is popped, $\pdpsingle$ first invokes $\textsc{TryGoalConnections}(x,\G^i(\hat{A}))$ to check whether $x$ admits a collision-free connector $\pi_{\mathrm{exit}}$ to a nearby exterior goal; if so, concatenating the backpointer path $\textsc{ExtractPath}(x)$ with $\pi_{\mathrm{exit}}$ solves the query (lines~\ref{line:try_goal}--\ref{line:return_sol}).
Otherwise, $\pdpsingle$ expands $x$ by applying every primitive $u\in\U_i$ to obtain $x'=u(x)$ (lines~\ref{line:for_prims}--\ref{line:apply_prim}).
For each successor pose $x'\notin\mathrm{CLOSED}$ that improves upon $g(x')$ and does not incur collisions along the action leading to it, as checked by $\textsc{Validate}(x,u)$ (lines~\ref{line:succ_filter}--\ref{line:validate_edge}), $\pdpsingle$ updates $g(x')$ and $\mathrm{parent}(x')$ and inserts or updates $x'$ in \emph{every} queue $\mathrm{OPEN}_k$ under $f_k(x')$ (lines~\ref{line:update_g}--\ref{line:push_succ}). Doing so shares newly reached free poses across all $M$ goal queues before marking $x$ as closed (line~\ref{line:mark_expanded}).

During expansion, $\pdpsingle$ tracks the minimum $h_j(x')$ among the successors inserted in that step (lines~\ref{line:hmin_init}, \ref{line:hmin_update}) and compares it against $H_j$, the smallest $h_j$ value observed by queue $j$ so far (initialized to $h_j(x^i_{\mathrm{asm}})$; line~\ref{line:init_queues}).
If $h_{\min}<H_j$, the record is lowered and $\textsc{Reward}(j,1)$ rewards this goal by incrementing $\alpha_j$; otherwise, $\textsc{Reward}(j,0)$ increments $\beta_j$ and penalizes this goal (line~\ref{line:progress_test}).
After each update, $\textsc{Reward}$ rescales $(\alpha_j,\beta_j)$ whenever $\alpha_j+\beta_j>C$ (lines~\ref{line:reward_proc}--\ref{line:reward_scale}), bounding accumulated evidence so focus shifts rapidly as geometry changes, while updating only the selected queue's parameters.
If all queues empty or the budget expires, the search returns $\emptyset$ (line~\ref{line:return_empty}).

\paragraph{Lazy edge validation}
\label{sec:lazy}
In Alg.~\ref{alg:pdp-query}, calling $\textsc{Validate}(x,u)$ eagerly during successor generation (line~\ref{line:validate_edge}) makes collision checking against $\B(\hat{A}\setminus\{P_i\})$ the dominant computational cost, spending checks on many edges whose endpoints are never popped for expansion.
To accelerate $\pdpsingle$ further, we employ lazy edge validation~\cite{cohen2014narm,dellin2016lazysp}, deferring $\textsc{Validate}(x,u)$ from expansion time (line~\ref{line:validate_edge}) until a candidate transition is actually popped from $\mathrm{OPEN}_j$ (line~\ref{line:pop_min}).
Crucially, this optimization is unavailable to physics-based planners such as ATA~\cite{tian2022assemble} and SBDP~\cite{lei2025state}: in simulation, contact alters the motion itself, so the planner does not know the successor pose $x'$---and cannot evaluate $h_k(x')$---without first executing a costly rollout.
In $\pdpsingle$, a geometric primitive $u\in\U_i$ yields $x'=u(x)$ in closed form (line~\ref{line:apply_prim}), so tentative successors can be scored by $f_k$ and inserted into all queues immediately without a collision check (contributing directly to $h_{\min}$ at line~\ref{line:hmin_update}).

Under lazy validation, $g(\cdot)$ records only \emph{validated} path costs: during expansion, candidate transitions with $g(x)+c(u)<g(x')$ are enqueued directly without calling $\textsc{Validate}$ or updating $g(x')$, so an unchecked edge that later collides never prunes an alternative valid route to $x'$.
When an unvalidated entry is popped from $\mathrm{OPEN}_j$, $\pdpsingle$ checks its incoming edge: if blocked, the entry is discarded and queue $j$ receives $\textsc{Reward}(j,0)$; if collision-free, $g(x)$ and $\mathrm{parent}(x)$ are updated (reopening $x$ if needed) and the validated pose is reinserted for expansion as in lines~\ref{line:try_goal}--\ref{line:progress_test}.

\subsection{PDP Parallel Outer Loop} 
\label{sec:parallel}
Disassembling a multi-part assembly introduces a second decision point beyond finding a single-part escape path: the planner must decide which parts $P_i\in\hat{A}$ are most likely to be unblocked and have disassembly paths.
This uncertainty motivates associating each remaining part with an extraction likelihood or priority score.
Standard disassembly baselines ignore this structure and sample candidate parts uniformly at random~\cite{tian2022assemble}, repeatedly spending budget on obstructed parts.
A reasonable improvement is to maintain a priority ordering---lowering the priority of parts whose bounded queries fail---and attempt candidates one at a time, but sequential evaluation underutilizes available compute resources and still stalls whenever a high-priority candidate turns out to be blocked.
Instead, PDP selects the top-$W$ highest-priority parts in $\hat{A}$ and runs independent instances of $\pdpsingle$ (Alg.~\ref{alg:pdp-query}) concurrently across workers, each searching against $\B(\hat{A}\setminus\{P_i\})$.

When the first query in a batch succeeds, the outer controller signals unfinished workers to terminate, avoiding wasted search on an outdated partial assembly. 
By the time the batch terminates, however, other workers may also have found valid removals.
Whereas concurrent work PEEL~\cite{bayraktar2026peel} commits only the first completed removal and discards the rest, we observe that \emph{all} successful extraction paths from the batch can be retained and executed sequentially without re-validation: because each path $\pi^i_{\mathrm{rem}}$ was planned in the more-confined free space $\Q^i_{\mathrm{free}}(\hat{A}\setminus\{P_i\})$ with every other active part still present as an obstacle, removing some of those parts first only enlarges the free space available to the remaining trajectories.
PDP therefore commits every completed removal to update $\hat{A}$, deprioritizes unsuccessful candidates, and dispatches the next top-$W$ batch until one part remains, finally reversing the committed removal order and paths $\{\pi^i_{\mathrm{rem}}\}$ to yield a sequential, collision-free assembly plan $(\prec,\{\pi^i\})$.
Prioritized batching and multi-removal retention substantially accelerate multi-part search (Sec.~\ref{sec:ablations}; Figs.~\ref{fig:ablation_success}--\ref{fig:worker-scaling}) while preserving resolution completeness (Sec.~\ref{sec:completeness}, Lemma~\ref{lem:outer-completeness}, Theorem~\ref{thm:pdp-completeness}).

\subsection{Theoretical Analysis}
\label{sec:completeness} 
As is customary with search-based planners, we establish \emph{resolution completeness} for PDP~\cite{lavalle2006planning}.
 
\begin{definition}[Resolution completeness]
\label{def:resolution-completeness} 
A planner reasoning over a discretized space (specified by its motion primitives) is \emph{resolution complete} if it finds a valid solution in finite time whenever one exists under that discretization.
\end{definition} 

\begin{lemma}[Resolution completeness of single-part search]
\label{lem:single-completeness}
$\pdpsingle$ is resolution complete under $\U_i$.
\end{lemma}
\begin{proof}
Let $G^i(\hat{A})$ be the implicit graph rooted at $x^i_{\mathrm{asm}}$ whose vertices are poses and whose edges are collision-free transitions induced by the finite primitive set $\U_i$.
Completeness follows directly from the completeness of A*-style best-first search over motion-primitive graphs~\cite{hart1968formal,cohen2010search,cohen2011single,aine2016multi}: every expanded pose enumerates all primitives in $\U_i$ and inserts every unexpanded valid successor into every queue $\mathrm{OPEN}_k$, and with positive primitive costs and nonnegative heuristics only finitely many states can be popped ahead of any frontier state.
Under lazy validation, candidate transitions are pruned only against already validated path costs, so a colliding edge never suppresses an alternative valid route~\cite{cohen2014narm,dellin2016lazysp}.
Thus no reachable pose on a valid path in $G^i(\hat{A})$ is missed, and $\pdpsingle$ eventually expands a goal-connecting pose.
\end{proof}

\begin{lemma}[Completeness of outer search]
\label{lem:outer-completeness}
Given a complete single-part planner, if $\hat{A}$ admits a sequential disassembly $(\prec,\{\pi^i_{\mathrm{rem}}\})$, PDP's outer loop extracts all parts from $\hat{A}$. 
\end{lemma}
\begin{proof}
Consider first the sequential case $W=1$.
Although PDP orders attempts by priority, deprioritizing failed queries ensures that the outer loop proceeds in rounds in which every remaining part in $\hat{A}$ is attempted at least once.
Because $\hat{A}$ admits a sequential disassembly $(\prec,\{\pi^i_{\mathrm{rem}}\})$, at least the first part in $\prec$ is immediately extractable, so a complete single-part planner is guaranteed to extract some valid part $P_k\in\hat{A}$ during the round---not necessarily the first part in $\prec$.
Crucially, committing $P_k$ greedily without backtracking cannot create a dead end: omitting $P_k$ from $(\prec,\{\pi^i_{\mathrm{rem}}\})$ leaves every remaining part $P_j\in\hat{A}\setminus\{P_k\}$ facing a subset of the obstacles present at its turn in $\prec$, so its witness path $\pi^j_{\mathrm{rem}}$ remains collision-free and exterior-separated.
Thus $\hat{A}\setminus\{P_k\}$ still admits a sequential disassembly, and repeating this argument over at most $|\hat{A}|-1$ rounds extracts all parts.

Now consider $W>1$, where a batch runs up to $W$ queries concurrently against $\hat{A}$ and collects a nonempty set of completed removals $B\subseteq\hat{A}$.
Each path $\pi^i_{\mathrm{rem}}$ for $P_i\in B$ was validated against all other active parts $\hat{A}\setminus\{P_i\}$; when $B$ is committed sequentially in any order after an earlier subset $D\subset B\setminus\{P_i\}$ has been removed, obstacle monotonicity gives $\B(\hat{A}\setminus(D\cup\{P_i\}))\subseteq\B(\hat{A}\setminus\{P_i\})$.
Shrinking the obstacle set cannot introduce collisions along $\pi^i_{\mathrm{rem}}$ or invalidate its exterior endpoint, so every path in $B$ remains valid without re-validation.
By the same monotonicity argument, omitting all of $B$ from $(\prec,\{\pi^i_{\mathrm{rem}}\})$ preserves a valid sequential disassembly for $\hat{A}\setminus B$, so induction over at most $|\hat{A}|-1$ batches extracts all parts from $\hat{A}$.
\end{proof}

\begin{theorem}[Completeness of PDP]
\label{thm:pdp-completeness}
PDP is resolution complete: whenever $\A$ admits a discrete disassembly under $\{\U_i\}$, PDP returns a valid assembly plan $(\prec,\{\pi^i\})$ in finite time.
\end{theorem}
\begin{proof}
By Lemma~\ref{lem:single-completeness}, $\pdpsingle$ is resolution complete; by Lemma~\ref{lem:outer-completeness}, the outer loop extracts all parts from $\A$, and reversing the removal order and paths $\{\pi^i_{\mathrm{rem}}\}$ gives $(\prec,\{\pi^i\})$.
\end{proof}

\section{Experimental Evaluation}
\label{sec:experiments}
\begin{figure*}[!t]
\centering
\includegraphics[width=\textwidth]{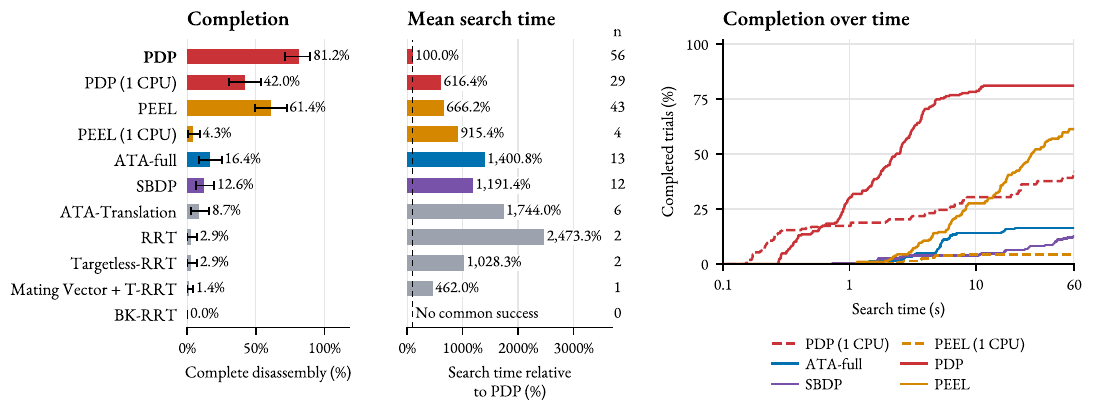}
\caption{Baseline comparison on all 69 assemblies (three seeds / 207 trials per primary method; one seed / 69 trials for ATA-Translation and the four RRT baselines). Left: completion rates with 95\% assembly-bootstrap intervals. Center: mean per-assembly search-time percentage relative to PDP ($100\%$) across the $n$ jointly solved assemblies. Right: completed trials over search time.}
\label{fig:primary-comparison} 
\end{figure*}
To be helpful in practice, assembly planning algorithms must be both efficient (finding solutions quickly) and geometrically correct (solutions are collision-free).
To evaluate PDP, we compared it against state-of-the-art geometric and physics-based planners on multi-part CAD assemblies with up to 201 parts, followed by component and scaling ablations in Sec.~\ref{sec:ablations}.
Across our experiments, PDP solved substantially more assemblies than existing baselines while requiring significantly less search time.

\subsection{Benchmark}
We constructed a new benchmark of 69 representative electromechanical assemblies drawn from robotics and aerospace---spanning gearboxes, robot mechanisms, mechanical interfaces, and rotational couplings (Fig.~\ref{fig:primary-assemblies})---totaling 2,282 collision-free rigid parts, with 2 to 201 parts per assembly (mean $33.1$, $\mathrm{SD}=34.7$, median $25$; 52 assemblies contain at least 10 parts and 14 contain at least 50).
We allowed up to 60 seconds of search (300 seconds of preprocessing) per assembly across three seeds -- yielding $207$ trials per planner.

We built this benchmark since the widely used ATA multi-part dataset~\cite{tian2022assemble} consists mostly of small models (mean $11.9$ parts, median $7$) and $84.2\%$ of its assemblies contain initial part intersections, precluding strict collision-free evaluation.

\subsection{Evaluated Methods}
\noindent\textbf{PDP (Ours).}
We evaluated PDP with $W=20$ concurrent workers on twenty CPUs (referred to simply as \textbf{PDP}), alongside a single-CPU variant (\textbf{PDP, 1 CPU}; $W=1$).
Each $\pdpsingle$ query placed $M=14$ exterior goals at the eight vertices and six face centers of a padded bounding box around $\hat{A}$ (with canonical identity orientation), using Euclidean translation difference heuristic $\mathrm{dist}(x,x^i_{\mathrm{goal},j}):=\|p(x)-p(x^i_{\mathrm{goal},j})\|_2$ with weight $w=5$ and Thompson cap $C=5$.
The primitive set $\U_i$ combined short $2.5$ mm translations and $0.1$ rad rotations.\footnote{Primitives act along the three world axes, plus translations along mesh-vertex principal components and volume-inertia axes.}

\noindent\textbf{PEEL.}
Concurrent work by \citet{bayraktar2026peel} is a very recent assembly by disassembly planner that parallelizes its computation of single-part extraction paths. Their algorithm, PEEL, operates in rounds, and on each iteration it dispatches multiple MAB-RRT~\cite{bayraktar2026scale} queries in parallel, waits for the first completed removal path to be found, and then cancels the rest.
To evaluate its planning core on our geometric benchmark independently of its ROS robot-grasping pipeline, we wrapped the authors' released C++ OMPL~\cite{sucan2012ompl} MAB-RRT implementation and candidate scheduler in a C++ adapter. We tested it over the same triangle meshes, exterior goal-bias poses, convex-hull separation, and collision-sampling resolution as PDP, evaluating both its twenty-CPU configuration (\textbf{PEEL}) and a serialized variant (\textbf{PEEL, 1 CPU}).

\noindent\textbf{ATA-full and ATA-Translation.}
\emph{Assemble Them All}~\cite{tian2022assemble} runs progressive-queue breadth-first search over physics rollouts in RedMax~\cite{wang2019redmax}, applying canonical forces and rotational torque fallbacks so contact guides parts through constrained interfaces.
We ran the official implementation, excluding simulator construction from search time (counted in preprocessing): \textbf{ATA-Translation} applies forces only, while \textbf{ATA-full} adds torques.

\noindent\textbf{SBDP.} 
\emph{State-Based Disassembly Planning}~\cite{lei2025state} extends ATA's simulator search by retaining intermediate part states across attempts and prioritizing actions via Directional Blocking Graphs (DBGs).
With no public code available, we built a reimplementation of its DBG variant on RedMax using the parameters of~\citet{lei2025state}.

\noindent\textbf{RRT-based baselines.}
Finally, we included four baselines distributed with ATA~\cite{tian2022assemble}: standard $\se$ \textbf{RRT}~\cite{lavalle1998rapidly}; \textbf{Targetless-RRT}~\cite{aguinaga2008parallel}, which grows trees toward the assembly exterior without a fixed goal pose; \textbf{Mating Vector + T-RRT}~\cite{ebinger2018general}, which attempts straight-line removals along face normals before falling back to Targetless-RRT; and \textbf{BK-RRT}~\cite{zickler2009efficient}, a kinodynamic RRT over physics rollouts.

\subsection{Evaluation Metrics}
We evaluated planners along two primary metrics:
\paragraph{Success rate.}
The percentage of trials that extracted every part within the 60-second search budget without introducing collisions.
Because physics-based planners use compliant signed-distance-field (SDF) contact models, \textbf{ATA} and \textbf{SBDP} received a permissive 5\,mm allowance, whereas \textbf{PDP} and \textbf{PEEL} used strict COAL~\cite{coalweb} mesh-to-mesh checks.

\paragraph{Planning wall-clock time.}
Cumulative assembly-search wall-clock 
time, excluding mesh or simulator 
preprocessing.

\subsection{Experimental Results}
\begin{figure*}[!t]
\centering
\includegraphics[width=\textwidth]{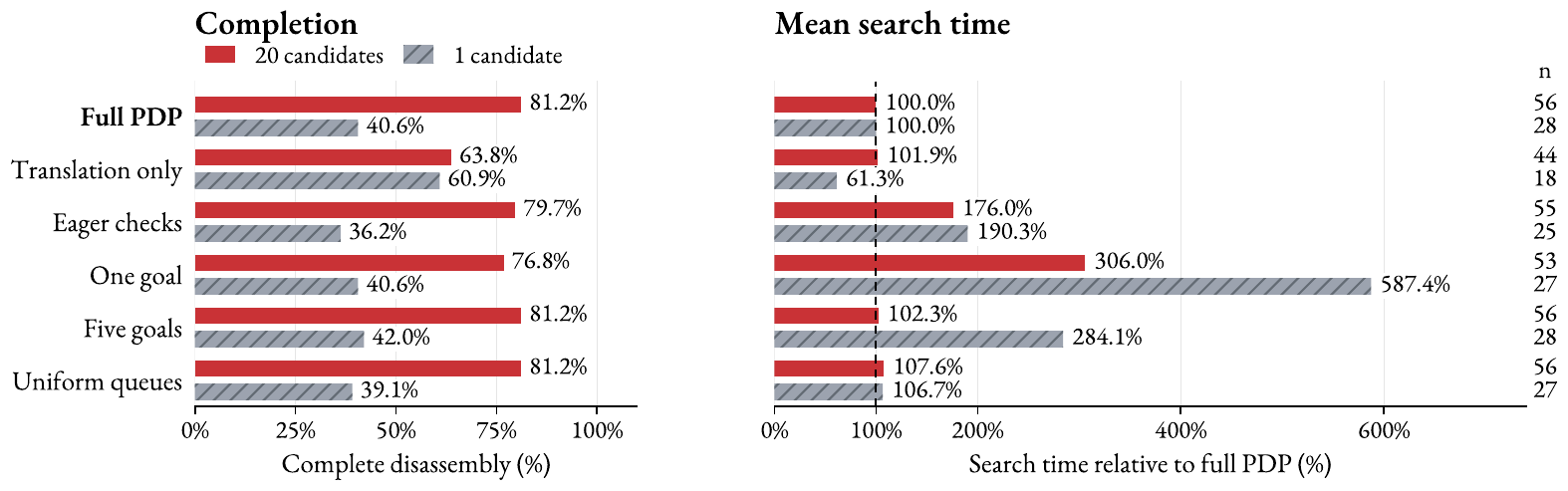}
\caption{Component ablations on the 69-assembly benchmark (seed 1) with $W=20$ vs.\ $W=1$ active candidates on twenty CPUs. Left: completion rate. Right: mean per-assembly search-time percentage relative to full PDP ($100\%$) across the $n$ jointly solved assemblies.} 
\label{fig:ablation_success}
\end{figure*}
Our results show that PDP rapidly computes collision-free assembly plans for large and realistic CAD models, achieving both the highest success rate and the lowest planning time across all evaluated methods (Fig.~\ref{fig:primary-comparison}).

\paragraph{Success rates.}
PDP completed $81.2\%$ of trials (Fig.~\ref{fig:primary-comparison}, left), outperforming PEEL at $61.4\%$.
Baseline configurations solved substantially fewer instances: one-CPU PDP completed $42.0\%$ of trials, compared with $16.4\%$ for ATA-full, $12.6\%$ for SBDP, and $4.3\%$ for one-CPU PEEL, while the five additional single-seed ATA baselines each solved at most $8.7\%$.
Interestingly, even though the physics-based planners ATA-full and SBDP reported native completion in $23.7\%$ and $32.4\%$ of trials, only $16.4\%$ and $12.6\%$ satisfied our permissive SDF penetration tolerance, whereas every plan returned by PDP and PEEL was strictly collision-free.

\paragraph{Planning runtime.}
Comparing raw runtimes across different solved sets would be misleading since baselines that timed out on harder assemblies would report the maximal runtime limit.
Instead, we report runtime ratios in mutually-solved assemblies. For each method, we took the $n$ assemblies mutually solved by both that method and PDP, and divide their search times to that of PDP (larger than $100\%$ means slower than PDP; Fig.~\ref{fig:primary-comparison}, center).
Across the $n=43$ assemblies solved by both PDP and PEEL, PEEL required $666.2\%$ of PDP's search time on average.
Single-CPU methods were slower by an order of magnitude even on the easier instances they managed to solve, averaging $616.4\%$ of PDP's time for one-CPU PDP ($n=29$), $915.4\%$ for one-CPU PEEL ($n=4$), $1{,}191.4\%$ for SBDP ($n=12$), $1{,}400.8\%$ for ATA-full ($n=13$), and $2{,}473.3\%$ for RRT ($n=2$). We omit preprocessing times to focus our results on search runtime, and note that across all 207 trials per method preprocessing averaged 85.2 seconds for ATA-full and 4.4 seconds for PDP.

\paragraph{Completion over time.}
Fig.~\ref{fig:primary-comparison} (right) plots the fraction of all $207$ trials completed as a function of elapsed search time.
PDP solved $74.9\%$ of all trials within just 5 seconds and $78.3\%$ within 10 seconds.
By contrast, at 10 seconds the strongest baseline (PEEL) solved only $27.5\%$ ($14.0\%$ at 5 seconds)---trailing even one-CPU PDP ($30.4\%$)---while ATA-full, one-CPU PEEL, and SBDP solved $14.0\%$, $4.3\%$, and $3.9\%$.

\subsection{Ablation Study}
\label{sec:ablations}
\begin{figure}[!t]
\centering
\includegraphics[width=\columnwidth]{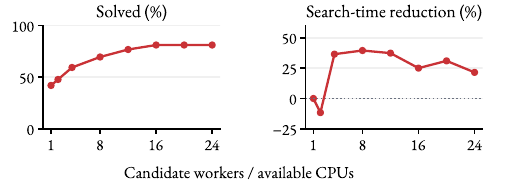}
\caption{Resource scaling on all 69 assemblies. Candidate fanout and available CPUs vary together. Left: complete-disassembly percentage, retaining failures. Right: median paired search-time reduction relative to one CPU on the 28 assemblies solved at every setting. Preprocessing is excluded.}
\label{fig:worker-scaling}
\end{figure}

To isolate which components drive PDP's performance, we evaluated six configurations under both parallel ($W=20$) and sequential ($W=1$) candidate scheduling on the 69-assembly benchmark (Fig.~\ref{fig:ablation_success}), alongside a worker-scaling sweep (Fig.~\ref{fig:worker-scaling}).
Broadly, parallel candidate batching doubled overall completion and unlocked the benefit of rotational primitives, while multi-goal search and lazy edge validation substantially accelerated $\pdpsingle$.

\paragraph{Lazy checks reduced search time}
On common successes, lazy validation cut median search time by 39.3\% in parallel and 37.4\% sequentially over eager checking. This benefit comes from deferring expensive collision checks from the moment states are encountered in the search to the moment when they become ``attractive'' for expansion. Empirically, this reduces the number of times expensive operations are invoked.

\paragraph{Rotational primitives pay off with parallelism}
Translation-only search solved 63.8\% of parallel trials and 60.9\% of sequential trials. Thanks to its smaller branching factor, it ran faster than full PDP sequentially and matched full PDP's search time on common parallel successes, making it a strong option when prior knowledge indicates that purely linear motions suffice.
For general mechanisms, however, rotational primitives unlock substantially higher success rates: in parallel PDP, adding rotation solved twelve additional assemblies with zero regressions (reaching 81.2\%) at virtually no runtime penalty on jointly solved cases.
In sequential mode, the larger action space traded higher capability for slower exploration under the 60-second budget, gaining ten new assemblies while losing twenty-four (40.6\%).
Parallel candidate batching cleanly absorbs this branching overhead, enabling PDP to leverage full 6-DoF motions while maximizing completion rate.

\paragraph{A single goal increased conditional search time}
One-goal search had significantly higher mean search-time than full PDP in both candidate settings (Fig.~\ref{fig:ablation_success}). About $\times 3$ slower for full PDP, and about $\times 6$ slower for its sequential version.
When we expanded the goal set to 5 goals, performance nearly matched full PDP's parallel mean but had a higher sequential mean. We leave optimization of goal poses to future work.

\paragraph{PDP improves with more workers}
When CPU availability and the number of concurrent candidates increased together, completion rose from 42.0\% with one CPU to 81.2\% with sixteen, and remained 81.2\% at twenty and twenty-four (Fig.~\ref{fig:worker-scaling}).
On the 28 assemblies solved at every worker setting, twenty CPUs used a median 31.0\% less search time than one CPU.

\section{Conclusion}
We introduce PDP, a parallel, multi-heuristic lazy search algorithm for geometric assembly planning directly from 3D CAD models.
Within each single-part query ($\pdpsingle$), PDP explores candidate escape paths toward multiple exterior goals over a shared motion-primitive graph, using Dynamic Thompson Sampling to adaptively focus expansions and lazy edge validation to defer expensive mesh collision checks.
In the outer loop, PDP dispatches prioritized batches of candidate part queries concurrently and exploits obstacle monotonicity to commit all completed removals from each batch sequentially. Experimentally, we have found PDP to be achieving substantial speedups over alternatives while guaranteeing resolution completeness. Encouraged by PDP's strong performance and implementation simplicity, we are hopeful that it would aid in accelerating industrial planning and robotic assembly.

\bibliography{mhmga_star_refs}
\end{document}